\documentclass[10pt,twocolumn,letterpaper]{article}
\usepackage[pagenumbers]{cvpr}
\usepackage{iftex}
\ifPDFTeX
\else\ifXeTeX
  \AtBeginDocument{}
\fi\fi

\usepackage[T1]{fontenc}\usepackage{times}

\usepackage{amsmath,amssymb,booktabs,graphicx,array,multirow}

\usepackage{tikz}

\usetikzlibrary{arrows.meta,positioning,fit,calc}

\definecolor{eventblue}{HTML}{176B91}

\definecolor{timeorange}{HTML}{AD641E}

\definecolor{eventpale}{HTML}{EAF3F7}

\usepackage[breaklinks,colorlinks,citecolor=eventblue,linkcolor=eventblue,urlcolor=eventblue]{hyperref}

\usepackage[capitalize]{cleveref}

\def\confName{CVPR}

\def\confYear{2027}

\newcounter{tempolamalgorithm}
\crefname{tempolamalgorithm}{Algorithm}{Algorithms}


\usepackage{capt-of}

\usepackage{dblfloatfix}
\usepackage{placeins}
\hypersetup{pdftitle={TempoLAM: Stable Event Content and Adaptive Temporal Alignment for Long-Horizon Manipulation},pdfauthor={Ziheng Xu, Huaidong Zhang}}

\title{TempoLAM: Stable Event Content and Adaptive Temporal Alignment for Long-Horizon Manipulation}
\author{Ziheng Xu, Huaidong Zhang\thanks{Corresponding author.}\\
South China University of Technology}
\date{}
\begin{document}
\maketitle
\begin{abstract}Long-horizon robotic manipulation requires consistent event intent across action chunks and control that responds to changes in execution tempo. Semantic events and action chunks operate at different timescales: one event can span multiple chunks, while the response to recent commands varies with interaction state. We introduce TempoLAM, an event-guided manipulation framework that combines stable event content with adaptive temporal conditioning. A causal Event Content Encoder (ECE) uses current observations, the instruction, and past-event memory to encode and hold the active event. A learned boundary head determines when to update this code and its memory. An Adaptive Temporal Mapper (ATM) summarizes timestamped visual changes and past commands to form an event-conditioned description of recent motion. The persistent event code and updated tempo context guide a pretrained vision-language-action policy through lightweight additive residuals. Experiments on RoboCasa365 and RoboDojo show improved task performance, event-semantic accuracy, and robustness to changes in execution tempo, while real-robot experiments further demonstrate gains over the baseline.
\end{abstract}
\section{Introduction}
\label{sec:intro}
Enabling robots to execute natural-language instructions through long-horizon manipulation remains a central challenge in general-purpose robot learning. Vision-language-action (VLA) models, including RT-2~\cite{zitkovich2023rt2}, OpenVLA~\cite{kim2025openvla}, and $\pi_0$~\cite{black2025pi0}, connect semantic understanding with continuous control. World models~\cite{gao2025adaworld,jiang2026olaf} and hierarchical policies~\cite{shi2025hirobot,ajay2023hip}, such as Director~\cite{hafner2022director} and Hierarchical Planning with Latent World Models~\cite{zhang2026hwm}, provide mechanisms for reasoning over long task horizons. For example, an instruction such as ``put the cup away in the cabinet'' may require opening the cabinet, grasping and transporting the cup, placing it at the target location, and completing the remaining operations. Although these transitions may share similar semantic intent across demonstrations, their visual trajectories, execution durations, and action magnitudes can differ substantially. A high-level controller must therefore represent stable event content while adapting its realization to the current execution context.

Prior approaches organize long-horizon behavior through skills, subgoals~\cite{black2024susie}, and predicted action sequences. SayCan~\cite{ichter2023saycan} uses language-guided skill selection, and HAMSTER~\cite{li2025hamster} supplies spatial intermediate plans. OpenVLA-OFT~\cite{kim2025oft} improves action-chunk generation, while V-JEPA 2~\cite{assran2025vjepa2} uses predicted latent states for goal-directed planning. These advances leave a specific control question: how should an ongoing semantic event condition the next action chunk as execution progresses? An event may span several chunks, while the changes required to complete it evolve with the current state. Pauses, retries, and changes in motion magnitude alter the response to recent commands. Addressing this requires both a consistent representation of the intended transition and a condition that relates recent motion to the current event and control history.

\begin{figure*}[!t]
\centering
\includegraphics[width=\textwidth]{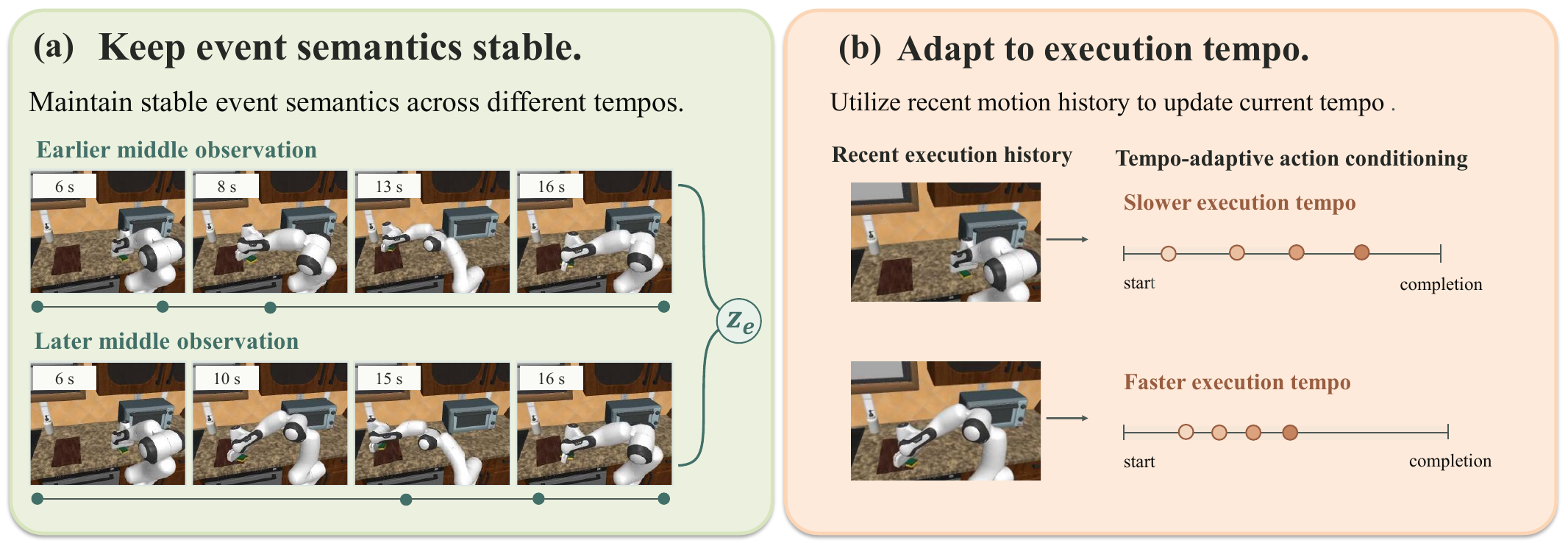}
\caption{\textbf{Stable event content and adaptive execution tempo.} (a) Corresponding stages of the same event can appear at different observation times, motivating a shared event identity. (b) Slower and faster executions produce different recent-motion histories, motivating a control condition that follows the observed response. ECE maintains event content across chunks, while ATM updates the tempo condition from execution history.}
\label{fig:motivation}
\end{figure*}

We introduce \textbf{TempoLAM}, an event-guided manipulation framework that combines stable event content with adaptive temporal conditioning. Figure~\ref{fig:motivation}(a) illustrates that the same event can retain its meaning when intermediate observations occur at different times; panel~(b) illustrates how the different motion histories produced by slower and faster execution inform adaptation to the task execution tempo. We therefore hold an event condition across action chunks and update a tempo condition from recent motion. These two conditions connect a consistent intended transition to the robot's changing response during execution.

We learn a causal Event Content Encoder (ECE) from demonstrations. ECE uses the observed context, task instruction, and ordered past-event memory to form the active code. It holds this code across chunks while continuing to read new observations for boundary detection. At a predicted transition, the previous code is added to memory and a new event is encoded. This organization preserves task context without regenerating the active intent at every action decision.

The Adaptive Temporal Mapper (ATM) combines adjacent visual changes, their elapsed time, recent commands, and the active event. A short-term moving average captures the persistence of feature motion, while a small network relates this history to the current state. The resulting tempo context updates at each decision. Lightweight projections add the event and tempo conditions to the pretrained VLA's state and action tokens, respectively, allowing persistent intent and recent execution evidence to jointly guide the next chunk.

Our contributions are threefold.
\begin{itemize}
    \item \textbf{Event Content Encoder (ECE).} ECE directly encodes the active event from causal observations and past-event memory. Holding this code across chunks provides a consistent event reference while retaining the order of prior event commitments.
    \item \textbf{Adaptive Temporal Mapper (ATM).} ATM combines timestamped visual changes and past commands into an event-conditioned tempo context. This gives the action policy access to recent motion responses alongside the persistent event reference.
    \item \textbf{Evaluation across tasks and execution tempos.} Across RoboCasa365, RoboDojo, execution-tempo interventions, and real-robot manipulation, TempoLAM consistently outperforms the baseline models.
\end{itemize}

\section{Related Work}
\label{sec:related}

\paragraph{Event structure for long-horizon control.}
Options~\cite{sutton1999options} and Director~\cite{hafner2022director} organize control into temporally extended skills and latent goals. UVD~\cite{zhang2024uvd} extracts visual subgoals from demonstrations, and THICK~\cite{gumbsch2024thick} learns temporal abstractions for world-model prediction. More recent methods make event structure explicit~\cite{peng2026eawm,cogwam2026}: S$^2$-HWM~\cite{zhang2026s2hwm} uses event evidence to schedule latent-goal updates, while WALL-WM~\cite{li2026wallwm} organizes video--action learning around semantic event descriptions. TempoLAM builds event structure directly into causal policy conditioning: ECE jointly learns event codes and boundary decisions, holds each active code across action chunks, and carries earlier codes forward as ordered context for the next event.

\paragraph{Learning control-relevant event representations.}
LAPA~\cite{ye2025lapa} learns latent-action targets from visual transitions for policy pretraining. UniVLA~\cite{bu2025univla} uses language and DINO features to emphasize task-related changes, while LAOM~\cite{nikulin2025laom} shows how visual distractors can compromise reconstruction-based action representations. TERRA~\cite{ding2026terra} summarizes temporal effects and aligns their behavior across initial states before using the resulting codes as policy-training targets. Transition-level supervision, however, leaves the persistence of one active event representation across successive control decisions implicit. TempoLAM trains ECE's causal entry code with event-effect and action supervision, then retains it until the next predicted boundary.

\paragraph{Event memory during execution.}
MemoryVLA~\cite{shi2026memoryvla} retrieves and fuses perceptual and cognitive memories at each decision. HAMLET~\cite{koo2025hamlet} compresses each observed step into a moment token and consolidates these tokens for action prediction. MemER~\cite{sridhar2025memer} retrieves task-relevant historical keyframes to support language-guided control, while MAP-VLA~\cite{li2026mapvla} matches execution to demonstration stages and retrieves prompts for a frozen policy. These approaches establish useful observation and stage histories; a complementary control requirement is to preserve the current event condition while advancing memory at event changes. TempoLAM uses ECE to keep the active code across chunks and append it once to ordered memory at each predicted boundary.

\paragraph{Execution history and tempo adaptation.}
ACT~\cite{zhao2023aloha} groups commands into action chunks. TEMPO~\cite{tempo2026} combines video-model motion features with ordered summaries of past commands to condition language and action modules. Real-Time Chunking (RTC)~\cite{black2025rtc} overlaps inference with execution and preserves the committed action prefix when generating the next chunk. AutoHorizon~\cite{wang2026autohorizon} adapts the executed prefix length before replanning. These methods improve historical context or action delivery; the observed response to issued commands provides an additional signal when execution tempo changes. TempoLAM uses ATM to summarize visual change per unit time and combine it with recent commands, the current state, and the held event code, yielding an event-conditioned response signal that updates during execution.

\section{Method}
\label{sec:method}

\subsection*{Problem Definition}
\label{sec:problem}
We consider language-conditioned, long-horizon manipulation learned from demonstrations. A task instruction $\ell\in\mathcal L$ is a sequence of language tokens, where $\mathcal L$ is the instruction space. At control step $t$, an observation $o_t$ comprises $C$ RGB camera images of height $H_I$ and width $W_I$, together with a proprioceptive vector $p_t\in\mathbb R^{d_p}$, where $d_p$ is the proprioceptive dimension. With image intensities normalized to $[0,1]$, the observation space is $\mathcal O=[0,1]^{C\times H_I\times W_I\times3}\times\mathbb R^{d_p}$. For a control interface of dimension $d_a$, each robot command $\mathbf a_t\in\mathbb R^{d_a}$ contains the native motion and gripper control fields. The output is an action chunk $A_t=(\mathbf a_t,\ldots,\mathbf a_{t+H-1})\in\mathbb R^{H\times d_a}$, where $H$ is the action horizon.

Let $s_t$ denote the observation timestamp in seconds. The available history $\mathcal H_t$ contains observations and timestamps up to $t$, together with commands issued before $t$. We learn from a dataset $\mathcal D=\{(\ell_i,\tau_i)\}_{i=1}^{N}$ of $N$ demonstrations, where $\tau_i=\{(o_{i,t},s_{i,t},\mathbf a_{i,t})\}_{t=0}^{T_i-1}$ is a trajectory of length $T_i$. Write $\theta$ for the pretrained policy parameters and $\psi$ for the added trainable parameters. The conditioned policy $\pi_{\theta,\psi}$ generates
\begin{equation}
 A_t\sim\pi_{\theta,\psi}(\,\cdot\mid\mathcal H_t,\ell).
\label{eq:problem}
\end{equation}
Our objective is to learn $\psi$ from demonstrated actions so that the policy maintains the intended event across chunks while adapting control to the observed execution tempo. The backbone parameters $\theta$ remain fixed in our simulation experiments, and every execution-time condition is causal. Real-robot adaptation additionally fine-tunes $\theta$ for the Piper embodiment (Section~\ref{sec:realworld}). Section~\ref{sec:training} defines the joint action and event-structure objective used to learn these conditions.

\begin{figure*}[!t]
\centering
\includegraphics[width=\textwidth]{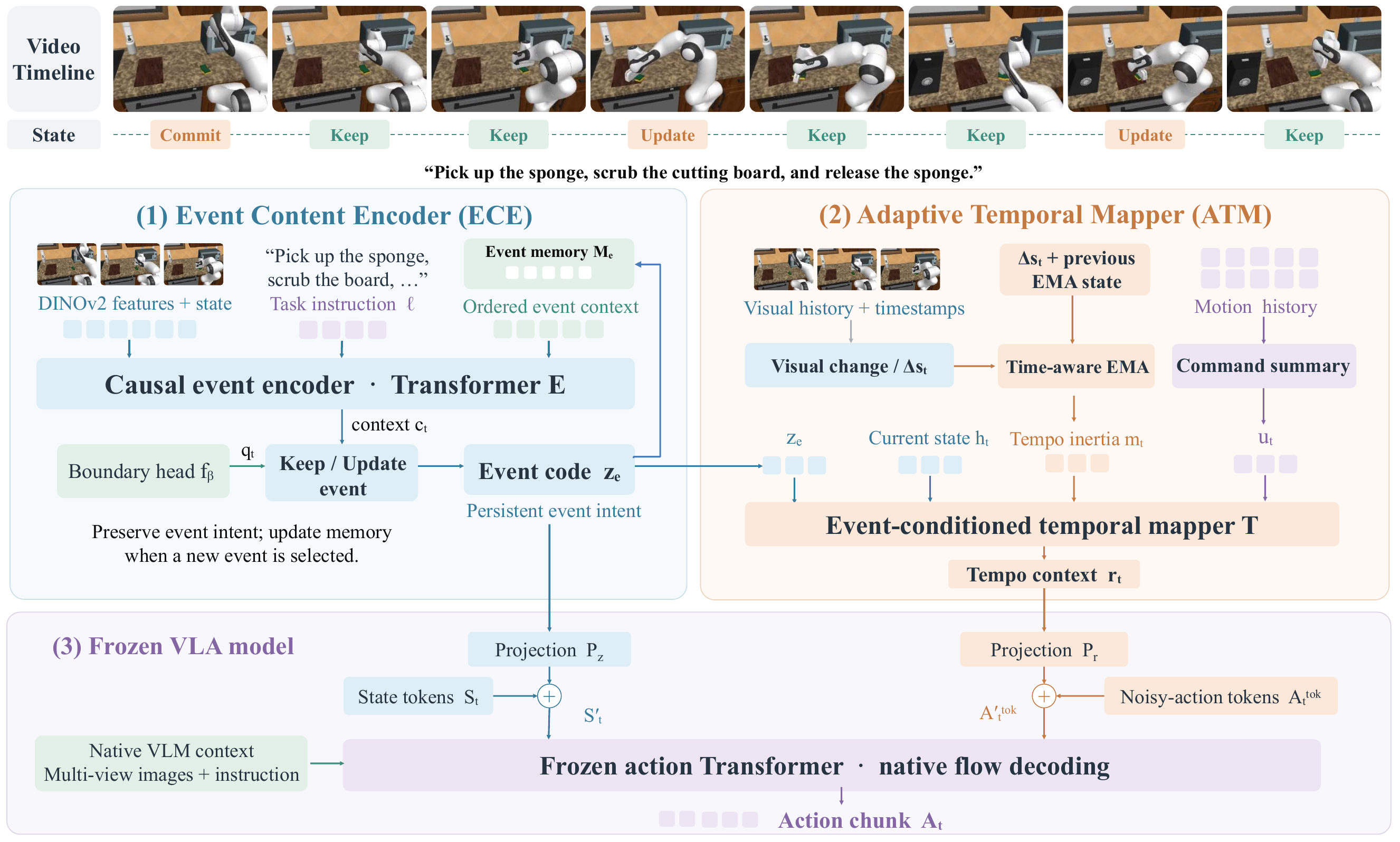}
\caption{\textbf{TempoLAM data flow.} The timeline shows when an event is committed, kept, or updated. (1) ECE combines visual states, the instruction, and ordered event memory $M_e$ to obtain context $c_t$; its boundary head controls when the held event code $z_e$ changes. (2) ATM combines timestamp-normalized visual changes, their EMA $m_t$, the current state $h_t$, past-command summary $u_t$, and $z_e$ to produce tempo context $r_t$. (3) Projectors $P_z$ and $P_r$ add the two conditions to state and noisy-action tokens, respectively. The frozen action Transformer retains native visual--language context and generates the next action chunk.}
\label{fig:overview}
\end{figure*}

\paragraph{Architecture overview.}
Figure~\ref{fig:overview} follows this computation from top to bottom. Its timeline illustrates the event code being committed, kept, and updated. Panel~(1) uses the Event Content Encoder (ECE) to encode the current event and maintain ordered event memory (Section~\ref{sec:ece}). Panel~(2) uses the Adaptive Temporal Mapper (ATM) to combine recent visual motion and command history into an event-conditioned tempo representation (Section~\ref{sec:tqm}). Panel~(3) projects these two outputs into additive residuals for the frozen action model (Section~\ref{sec:control}). Thus, event content supplies a persistent reference while the tempo condition is recomputed as execution changes.

\subsection{Event Content Encoder}
\label{sec:ece}
\paragraph{Preprocessing and role.}
Universal Visual Decomposer (UVD)~\cite{zhang2024uvd} groups each demonstration into candidate event intervals using frozen visual features. These intervals supply boundary and effect targets during training; Section~\ref{sec:training} defines their use. ECE turns the observed execution prefix into a continuous event code that guides several action chunks. It also decides when to replace this code and stores earlier codes as context for the next event, corresponding to the encoder, boundary, and memory blocks in Figure~\ref{fig:overview}(1).

\paragraph{Inputs and state features.}
Frozen DINOv2~\cite{oquab2024dinov2} encodes the primary-view image $I_t$ as $v_t\in\mathbb R^{1536}$. We fuse $v_t$ and standardized proprioception $\bar p_t$ into $h_t\in\mathbb R^{256}$ using linear projections $P_I,P_p$ and layer normalization $\operatorname{LN}$~\cite{ba2016layernorm}:
\begin{equation}
 h_t=\operatorname{LN}(P_Iv_t+P_p\bar p_t).
\label{eq:state}
\end{equation}
A projected embedding from the frozen language encoder supplies an instruction token $w\in\mathbb R^{256}$ from $\ell$. 

Let $e$ index the active event and $a_e$ be its entry step. ECE receives the recent state matrix $X_t\in\mathbb R^{L_t\times256}$, containing the latest $L_t\leq8$ observed tokens, and the ordered memory $M_e\in\mathbb R^{K_e\times128}$, containing $K_e\leq8$ earlier committed event codes. It outputs a current context $c_t\in\mathbb R^{256}$, a held event code $z_e\in\mathbb R^{128}$, and a boundary probability $q_t\in[0,1]$.

\paragraph{Encode and commit the event.}
The encoder $E$ is a two-layer causal Transformer~\cite{vaswani2017attention} of width 256. A linear projection lifts each memory code to that width. The instruction and ordered memory tokens precede the state tokens; token-type and position embeddings distinguish their roles and order. Each state token attends to this prefix and to states no later than itself. A linear head $W_z\in\mathbb R^{128\times256}$ maps the latest context to the event space, and $\operatorname{normalize}$ rescales its output to unit Euclidean norm:
\begin{equation}
 \begin{aligned}
 c_t&=E(X_t,w,M_e),\\
 z_e&=\operatorname{normalize}(W_zc_{a_e}).
 \end{aligned}
\label{eq:ece}
\end{equation}
The first line updates the contextual evidence as observations arrive. The second line runs at event entry and commits the condition used by subsequent chunks, corresponding to the transition from \emph{Commit} to \emph{Keep} in Figure~\ref{fig:overview}. This separation lets new evidence inform switching while the action model retains the same intended transition.

\paragraph{Keep or update.}
The boundary head compares current evidence with the event being executed. Its inputs are $c_t$, the stored entry token $h_{a_e}\in\mathbb R^{256}$, and $z_e$. Let $f_b:\mathbb R^{640}\to\mathbb R$ be a two-layer MLP with hidden width 128, $\sigma$ the sigmoid function, and brackets denote vector concatenation. The boundary probability is
\begin{equation}
 q_t=\sigma\!\left(f_b([c_t;h_{a_e};z_e])\right).
\label{eq:boundary}
\end{equation}
At each replan, after the active event has executed at least one chunk, the controller compares $q_t$ with a validation-selected threshold. Below the threshold it keeps $z_e$; above it, it appends $z_e$ once to memory, retains the latest eight entries, and computes the new code from the current observation with the updated memory. The observation cache persists across the switch. As indicated by the top timeline in Figure~\ref{fig:overview}, memory advances at event changes, while observations continue to arrive within an event. Keeping repeated event occurrences as separate ordered entries preserves their task context.

\subsection{Adaptive Temporal Mapping}
\label{sec:tqm}
ATM forms the changing control condition for the active event. Its role is to summarize the response to recent commands so that the next chunk can account for execution tempo. As shown in Figure~\ref{fig:overview}(2), it takes timestamped visual features, the current state $h_t$, the held event code $z_e$, and previously issued commands. Its output is a tempo context $r_t\in\mathbb R^{64}$, which guides action generation in Section~\ref{sec:control}.

\paragraph{Measure adjacent visual changes.}
Let $t^-$ identify the previous observed sample and $\Delta s_t=s_t-s_{t^-}>0$ be the actual elapsed time. A learned linear map $P:\mathbb R^{1536}\to\mathbb R^{64}$ projects the feature difference, producing a change-per-second vector $d_t\in\mathbb R^{64}$:
\begin{equation}
 d_t=\frac{P(v_t-v_{t^-})}{\Delta s_t}.
\label{eq:motion}
\end{equation}
Dividing by elapsed time gives changes sampled at different observation rates a common temporal unit. The vector measures motion in feature space and is used as a learned control cue.

\paragraph{Summarize motion persistence.}
We use an exponential moving average (EMA) $m_t\in\mathbb R^{128}$ to retain recent motion direction and activity. Its input concatenates $d_t$ and its elementwise absolute value $|d_t|$. Let $\kappa=0.5$ seconds be the memory time constant and $\rho_t\in(0,1)$ the decay factor:
\begin{equation}
 \begin{aligned}
 \rho_t&=\exp(-\Delta s_t/\kappa),\\
 m_t&=\rho_t m_{t^-}+(1-\rho_t)[d_t;|d_t|].
 \end{aligned}
\label{eq:inertia}
\end{equation}
The signed half retains the direction of recent change; the absolute half retains activity even when opposite changes cancel. Decay depends on elapsed seconds, giving the memory a consistent time scale. This is the \emph{visual change / elapsed time} $\rightarrow$ \emph{time-aware EMA} $\rightarrow$ \emph{tempo inertia} path in Figure~\ref{fig:overview}(2). At an event entry, the filter starts from zero with the current feature as its reference; each subsequent observation contributes one update.

\paragraph{Relate motion to the event and commands.}
The command summary $u_t\in\mathbb R^{2d_a}$ concatenates time-weighted means of normalized commands and their elementwise absolute values. It uses the preceding 0.5 seconds, restricted to the current event, and weights each issued command by its duration within that window. Commands use the frozen executor's stored per-coordinate action normalizer, identical to that used for its action targets; only the executed prefix contributes. This pairs observed change with the commands that preceded it. A two-layer MLP $T:\mathbb R^{512+2d_a}\to\mathbb R^{64}$, with hidden width 128 and GELU activation~\cite{hendrycks2016gelu}, computes
\begin{equation}
 r_t=T([m_t;h_t;z_e;u_t]).
\label{eq:tempo}
\end{equation}
Here motion history describes the recent response, the current state describes the interaction now, and the event code identifies the intended transition. Their combination distinguishes similar visual changes occurring under different commands or event intentions. The $z_e$ connection from panel~(1) to mapper $T$ in panel~(2) of Figure~\ref{fig:overview} makes the changing tempo context conditional on the same event that guides the state residual. ATM recomputes $r_t$ at each action decision while ECE keeps $z_e$ until an event boundary.

\subsection{Policy Conditioning}
\label{sec:control}
This interface turns the ECE and ATM outputs into conditions for frozen Xiaomi-Robotics-1~\cite{xiaomi2026robotics1}. Figure~\ref{fig:overview}(3) shows two additive residual paths~\cite{he2016resnet,houlsby2019adapters}: event content enters the state tokens, and tempo enters the noisy-action tokens. Let $S_t\in\mathbb R^{N_s\times D_s}$ and $A_t^{\rm tok}\in\mathbb R^{N_a\times D_a}$ denote these native sequences, where $N_s,N_a$ are token counts and $D_s,D_a$ their respective widths. These sizes follow the backbone's native interface.

The projectors $P_z:\mathbb R^{128}\to\mathbb R^{D_s}$ and $P_r:\mathbb R^{64}\to\mathbb R^{D_a}$ are two-layer MLPs with hidden width 256. Write $S'_t$ and ${A'}_t^{\rm tok}$ for the conditioned sequences and $\mathbf1_n$ for an $n$-element column of ones. Broadcasting each projected vector over its sequence gives
\begin{equation}
 \begin{aligned}
 S'_t&=S_t+\mathbf1_{N_s}P_z(z_e)^\top,\\
 {A'}_t^{\rm tok}&=A_t^{\rm tok}+\mathbf1_{N_a}P_r(r_t)^\top.
 \end{aligned}
\label{eq:bridge}
\end{equation}
Both outputs preserve the native token shapes. The event residual is added after proprioceptive embedding and the tempo residual after noisy-action embedding, before the action Transformer. Their final projection layers start at zero, preserving the pretrained policy at initialization. The native visual--language context remains available to the decoder.

The two residuals are computed once per chunk and reused during its native flow-decoding iterations. The decoder produces $A_t$, the robot executes it, and the resulting observations and command history feed the next ECE and ATM update. Algorithm~\ref{alg:tempolam_execution} summarizes this loop.
\begin{figure}[!tb]
\centering\begin{minipage}{\columnwidth}
\refstepcounter{tempolamalgorithm}
\label{alg:tempolam_execution}
\footnotesize
\noindent\hrulefill\par
\noindent\textbf{Algorithm \thetempolamalgorithm\quad Causal Event and Tempo Conditioning}\par
\noindent\textbf{Input:} instruction $\ell$, frozen policy, trained ECE, ATM, and projectors.\par
\noindent\textbf{Initialize:} empty memory $M_e$, no active code, zero motion state $m_t$.\par
\begin{tabular}{@{}r@{\quad}p{.89\columnwidth}@{}}
1 & \textbf{while} the episode is active \textbf{do}\\
2 & \quad Consume each new timestamped observation once; compute $v_t,h_t$; initialize the feature/time cache on the first observation, otherwise update $m_t$ by Eqs.~\ref{eq:motion}--\ref{eq:inertia}.\\
3 & \quad Compute the current ECE context $c_t$ from available observations, instruction, and memory. If an event is active, compute $q_t$ using Eq.~\ref{eq:boundary}.\\
4 & \quad \textbf{if} an active event has executed a chunk and $q_t$ exceeds its threshold, append its code to $M_e$ and clear the active code.\\
5 & \quad \textbf{if} no code is active, recompute the entry context with current memory, commit $z_e$, record $h_{a_e}$, and reset $m_t$ with the current feature/time as reference.\\
6 & \quad Compute the past-command summary and tempo context using Eq.~\ref{eq:tempo}.\\
7 & \quad Adapt state and action tokens by Eq.~\ref{eq:bridge}; generate and execute the native action chunk.\\
8 & \quad Retain issued commands and accept the next observations.\\
9 & \textbf{end while}\\
\end{tabular}
\par\noindent\hrulefill
\end{minipage}
\end{figure}

\subsection{Training Objective}
\label{sec:training}
We jointly optimize ECE, ATM, and their projections using demonstrated actions and UVD event intervals. The native flow-matching loss $\mathcal L_{\rm act}$~\cite{lipman2023flowmatching} trains the added conditions through the frozen action decoder. For an event entry $a_e$, let $b_e$ be its assigned UVD endpoint and $y_t=\mathbf1[t\geq b_e]$ indicate whether that endpoint has been reached. The boundary loss $\mathcal L_b$ is binary cross-entropy between $q_t$ and $y_t$. A training-only decoder predicts the visual displacement $v_{b_e}-v_{a_e}$ from the committed code $z_e$; its normalized Huber loss~\cite{huber1964robust}, $\mathcal L_{\rm eff}$, encourages the code to describe the intended state transition.

Let $\lambda_b$ and $\lambda_{\rm eff}$ be the nonnegative auxiliary weights. With $\psi$ containing all added parameters and the auxiliary decoder, the joint objective is
\begin{equation}
 \min_{\psi}\;\mathcal L_{\rm act}+\lambda_b\mathcal L_b
       +\lambda_{\rm eff}\mathcal L_{\rm eff},
 \qquad \theta\;\text{fixed}.
\label{eq:train}
\end{equation}
Action supervision makes ECE and ATM useful for control, while the auxiliary terms organize event boundaries and content. ECE inputs remain causal; future endpoint features appear only in the training targets. Sequential replay constructs event memory during training, and the auxiliary decoder is removed at deployment. 

\section{Experiments}
\label{sec:experiments}
We evaluate TempoLAM on RoboCasa365, RoboDojo, and physical manipulation with the AgileX Piper arm. We then test robustness to execution-tempo interventions on RoboCasa365. Controlled event-representation comparisons and component ablations examine the roles of causal event content and execution history.

\subsection{Experimental Setup}
\label{sec:setup}
\paragraph{Benchmarks and execution.}
We evaluate TempoLAM on RoboCasa365~\cite{nasiriany2026robocasa365} and RoboDojo~\cite{chen2026robodojo} with Xiaomi-Robotics-1~\cite{xiaomi2026robotics1} as the executor, seed 42, and 50 episodes per task, following each benchmark's task horizon and success criterion. RoboCasa365 comprises 18 Atomic-Seen (AS), 16 Composite-Seen (CS), and 16 Composite-Unseen (CU) tasks, totaling 2,500 episodes. Success is averaged over tasks within each group, and the overall result weights the groups by their task counts. RoboDojo reports both stage-wise Score and complete-task success (SR) for each task group. 

\subsection{RoboCasa365 and RoboDojo Experiments}
\label{sec:taskresults}
We compare task success on RoboCasa365 and stage-wise Score and success on RoboDojo using the protocols in Section~\ref{sec:setup}. Tables~\ref{tab:main} and~\ref{tab:robodojo} report the two benchmarks.
\begin{table}[!ht]
\centering\footnotesize
\caption{\textbf{RoboCasa365 results.} Success rates (\%) across the three task groups and overall~\cite{robocasa2026leaderboard}. $\dagger$ marks our frozen backbone.}
\label{tab:main}
\setlength{\tabcolsep}{3pt}
\renewcommand{\arraystretch}{1.1} 
\begin{tabular*}{\columnwidth}{@{\extracolsep{\fill}}lcccc@{}}
\toprule
Method & AS & CS & CU & Overall\\
\midrule
Paimon-0~\cite{robocasa2026leaderboard} & 79.3 & 55.8 & 36.7 & 58.1\\
Phasor-m7~\cite{robocasa2026leaderboard} & 78.7 & 57.4 & 31.5 & 56.8\\
Meituan-Robotics-0~\cite{robocasa2026leaderboard} & 77.3 & 57.8 & 27.1 & 55.0\\
LoopWAM~\cite{robocasa2026leaderboard} & 78.0 & 48.3 & 15.4 & 48.5\\
GR00T N1.5~\cite{nvidia2025gr00t15} & 50.7 & 14.8 & 2.7 & 23.9\\
GR00T N1.6~\cite{robocasa2026leaderboard} & 51.1 & 9.4 & 1.7 & 21.9\\
$\pi_{0.5}$~\cite{black2025pi05} & 39.6 & 7.1 & 1.2 & 16.9\\
$\pi_0$~\cite{black2025pi0} & 34.6 & 6.1 & 1.1 & 14.8\\
Diffusion Policy~\cite{chi2023diffusionpolicy} & 15.7 & 0.2 & 1.3 & 6.1\\
Xiaomi-Robotics-1$^{\dagger}$~\cite{robocasa2026leaderboard} & 80.2 & 57.1 & 32.1 & 57.4\\
\midrule
TempoLAM & \textbf{84.4} & \textbf{62.5} & \textbf{37.1} & \textbf{62.3}\\
\bottomrule
\end{tabular*}
\end{table}
TempoLAM reaches 84.4\%, 62.5\%, and 37.1\% on AS, CS, and CU, improving over native XR-1 by 4.2, 5.4, and 5.0 points (Table~\ref{tab:main}). The gains on CS and CU indicate improved execution on both familiar and new task combinations.

\begin{table}[!ht]
\centering\footnotesize
\caption{\textbf{RoboDojo results.} Cells report Score (0--100) / SR (\%). Generalize averages standard and randomized scenes equally~\cite{robodojo2026leaderboard}. $\dagger$ marks our frozen backbone.}
\label{tab:robodojo}
\setlength{\tabcolsep}{2pt}
\renewcommand{\arraystretch}{1.15} 
\resizebox{\columnwidth}{!}{%
\begin{tabular}{lcccc}
\toprule
Method & Generalize & Precision & Long-Horizon & Open\\
\midrule
ACT (per-task)~\cite{zhao2023aloha} & 0.69 / 0.56 & 0.85 / 0.00 & 1.73 / 0.92 & 0.00 / 0.00\\
GR00T N1.7~\cite{robodojo2026leaderboard} & 2.16 / 1.22 & 2.54 / 0.67  & 8.30 / 3.58 & 0.18 / 0.17\\
$\pi_0$~\cite{black2025pi0} & 3.94 / 2.55 & 3.56 / 0.75 & 6.19 / 2.00 & 0.25 / 0.25\\
$\pi_{0.5}$~\cite{black2025pi05} & 13.38 / 8.17 & 12.40 / 5.50 & 23.54 / 14.67 & 1.98 / 1.67\\
OpenWAM-$\alpha$~\cite{robodojo2026leaderboard} & 20.71 / 14.83 & 18.45 / 9.25 & 34.93 / 25.33 & 1.41 / 1.08\\
EWAM~\cite{robodojo2026leaderboard} & 15.12 / 9.67 & 22.15 / 12.33 & 30.23 / 18.08 & 1.12 / 0.75\\
HWM-CogWAM~\cite{cogwam2026,robodojo2026leaderboard} & 12.78 / 9.28 & 20.54 / 14.58 & 27.35 / 18.17 & 2.86 / 2.67\\
XR-1$^{\dagger}$ & 23.54 / 17.00 & 26.69 / 18.83  & 38.39 / 23.67 & 3.94 / 3.58\\
TempoLAM & \textbf{27.66 / 19.67} & \textbf{28.76 / 20.50}  & \textbf{44.79 / 26.75} & \textbf{4.32 / 3.75}\\
\bottomrule
\end{tabular}}
\end{table}
TempoLAM exceeds native XR-1 in Score and SR across all RoboDojo groups (Table~\ref{tab:robodojo}). Generalize SR improves by 2.67 points; Long-Horizon reaches 44.79 / 26.75 versus 38.39 / 23.67. Precision and Open also improve to 28.76 / 20.50 and 4.32 / 3.75, showing gains across task horizon and scene variation.

\begin{figure*}[!t]
\centering
\includegraphics[width=\textwidth]{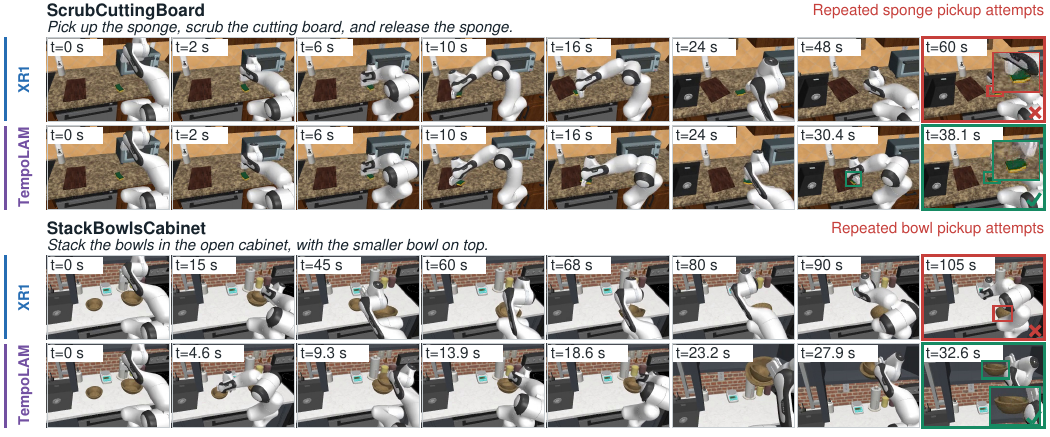}
\caption{\textbf{Two-task execution on RoboCasa365.} Each task shows native Xiaomi-Robotics-1 (XR-1) and TempoLAM in two rows of eight keyframes. Timestamps are elapsed seconds; boxes and same-frame insets identify the targets. Check and cross marks denote recorded outcomes of the complete rollouts. }
\label{fig:qualitative}
\end{figure*}

Figure~\ref{fig:qualitative} compares two RoboCasa365 rollouts at key interaction stages. Native XR-1 repeatedly attempts to pick up the target sponge or bowl, while TempoLAM secures the target and completes the subsequent manipulation. These examples illustrate how sustained event conditioning supports multi-stage execution.

\subsection{Real-World Experiments}
\label{sec:realworld}
\begin{figure*}[!t]
\centering
\includegraphics[width=\textwidth]{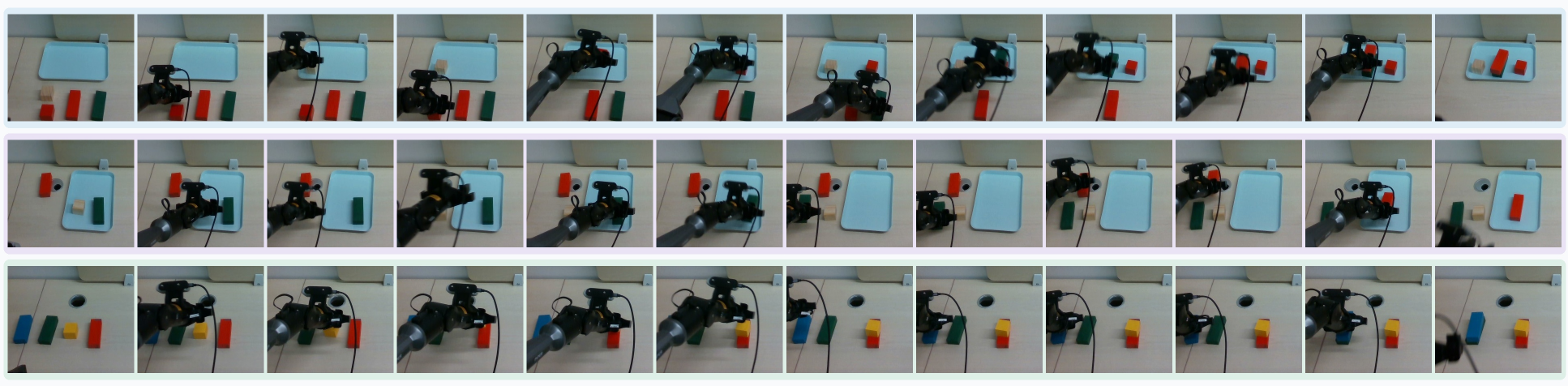}
\caption{\textbf{AgileX Piper task execution with TempoLAM.} Each row contains 12 uniformly sampled frames from one recorded execution, following the task order described in the text. All frames are cropped to the manipulation workspace.}
\label{fig:piper}
\end{figure*}

We evaluate three tasks on the AgileX Piper arm. In \textbf{(1) Ordered Tray Stacking}, a wooden block goes on the tray's left, a red block on its right, a green long block between them, and a red long block from outside the tray on top of the green block. In \textbf{(2) Plate Clearing and Replacement}, the wooden block and then the green long block are removed from the plate, followed by placing the red rectangular block into the plate. In \textbf{(3) Two-Pair Block Stacking}, the yellow cube is placed on the red bar, then the blue bar on the green bar. We collect 20 three-camera demonstrations per task (60 in total). Both the XR-1 baseline and TempoLAM undergo full fine-tuning on the collected data. Each method is evaluated for 20 trials per task; success requires completing the full instructed sequence.

\begin{table}[!h]
\centering\footnotesize
\caption{\textbf{AgileX Piper results.} Success rates (\%); each task uses 20 trials per method, with 60 trials overall.}
\label{tab:realworld}
\begin{tabular*}{\columnwidth}{@{\extracolsep{\fill}}lcccc@{}}
\toprule
Method & Task 1 & Task 2 & Task 3 & Overall\\
\midrule
Fine-tuned XR-1 &25.0&55.0&35.0&38.3\\
TempoLAM &\textbf{45.0}&\textbf{65.0}&\textbf{55.0}&\textbf{55.0}\\
\bottomrule
\end{tabular*}
\end{table}
Table~\ref{tab:realworld} shows that TempoLAM succeeds in 9, 13, and 11 trials, compared with 5, 11, and 7 for fine-tuned XR-1. The gains are 20, 10, and 20 percentage points, with 33/60 successes overall versus 23/60 (55.0\% versus 38.3\%). The 16.7-point overall improvement extends the benefits of event and tempo conditioning to physical manipulation. Figure~\ref{fig:piper} shows chronological keyframes from TempoLAM executions on the three tasks.

\subsection{Temporal Robustness Experiments}
\label{sec:timeexp}
We use the same 16 RoboCasa365 Composite-Seen tasks and 25 initial states per task (400 rollouts per condition, seed 42), evaluating two interventions separately. Observation multipliers change the sampling interval: $2\times$ provides sparser observations and $0.5\times$ denser observations, with the control clock unchanged. Execution-speed multipliers resample each planned path along its time axis: $0.75\times$ takes longer and $1.25\times$ less time, preserving the planned geometric path and endpoint. The multiplier controls the execution duration of the planned path. Both methods start at nominal tempo and share pre-generated random switch indices on the action-chunk sequence, independently of event boundaries. Each setting (nominal or perturbed) persists for multiple chunks. Initial states are shared; policies receive no multiplier or switch notification. We report full-task success under these within-rollout changes.

\begin{table}[!ht]
\centering\footnotesize
\caption{\textbf{Observation and execution changes on RoboCasa365.} Success rates (\%) over 25 episodes for each of the 16 Composite-Seen tasks.}
\label{tab:time}
\setlength{\tabcolsep}{5pt}
\begin{tabular*}{\columnwidth}{@{\extracolsep{\fill}}lccc@{}}
\toprule
Intervention & Scale &  Xiaomi-Robotics-1 & TempoLAM \\
\midrule
Observation interval &$2\times$&41.5&\textbf{51.3}\\
Observation interval &$0.5\times$&47.3&\textbf{53.8}\\
Execution speed &$0.75\times$&44.0&\textbf{53.5}\\
Execution speed &$1.25\times$&48.5&\textbf{57.0}\\
\bottomrule
\end{tabular*}
\end{table}
Table~\ref{tab:time} shows that TempoLAM outperforms native XR-1 in all four conditions: by 9.8 and 6.5 points under observation changes, and 9.5 and 8.5 points under execution-speed switches. The pattern shows that the event condition and observed motion history help maintain performance as execution tempo changes.

\subsection{Event Representation Analysis}
\label{sec:semantic}
We measure global and within-task Recall@1 on 317 causal TEST event entries from 100 RoboCasa365 trajectories against a disjoint DEV gallery of 127 entries from 40 trajectories. Learned encoders share up to eight timestamped image-state pairs, instruction and event memory, training data, supervision, and update budget. We use cosine nearest-neighbor retrieval and average results equally across test trajectories. A frozen DINOv2 visual-only reference uses the same query times; its scores are reported alongside the learned encoders. 

\begin{table}[!ht]
\centering\footnotesize
\caption{\textbf{Event retrieval on RoboCasa365 (\%).} The learned encoders share causal inputs and training conditions. Frozen DINOv2 provides a visual-only reference at the same query times. Entries report trajectory-averaged Recall@1.}
\label{tab:semantic}
\setlength{\tabcolsep}{5pt}
\begin{tabular*}{\columnwidth}{@{\extracolsep{\fill}}lcc@{}}
\toprule
Encoder & Global & Within-task\\
\midrule
DINOv2~\cite{oquab2024dinov2} &69.1&79.7\\
Temporal pooling + MLP &45.7&51.3\\
Causal GRU~\cite{cho2014learning} &63.2&69.1\\
ECE &\textbf{83.8}&\textbf{91.8}\\
\bottomrule
\end{tabular*}
\end{table}
In Table~\ref{tab:semantic}, ECE reaches 83.8\% global and 91.8\% within-task Recall@1, exceeding the causal GRU by 20.6 and 22.7 points. It exceeds temporal pooling + MLP by 38.1 and 40.5 points. ECE also exceeds the frozen DINOv2 visual reference by 14.7 and 12.1 points. The matched-input comparison with the learned encoders supports the benefit of ECE's event representation.

\begin{figure}[!t]
\centering
\includegraphics[width=\columnwidth]{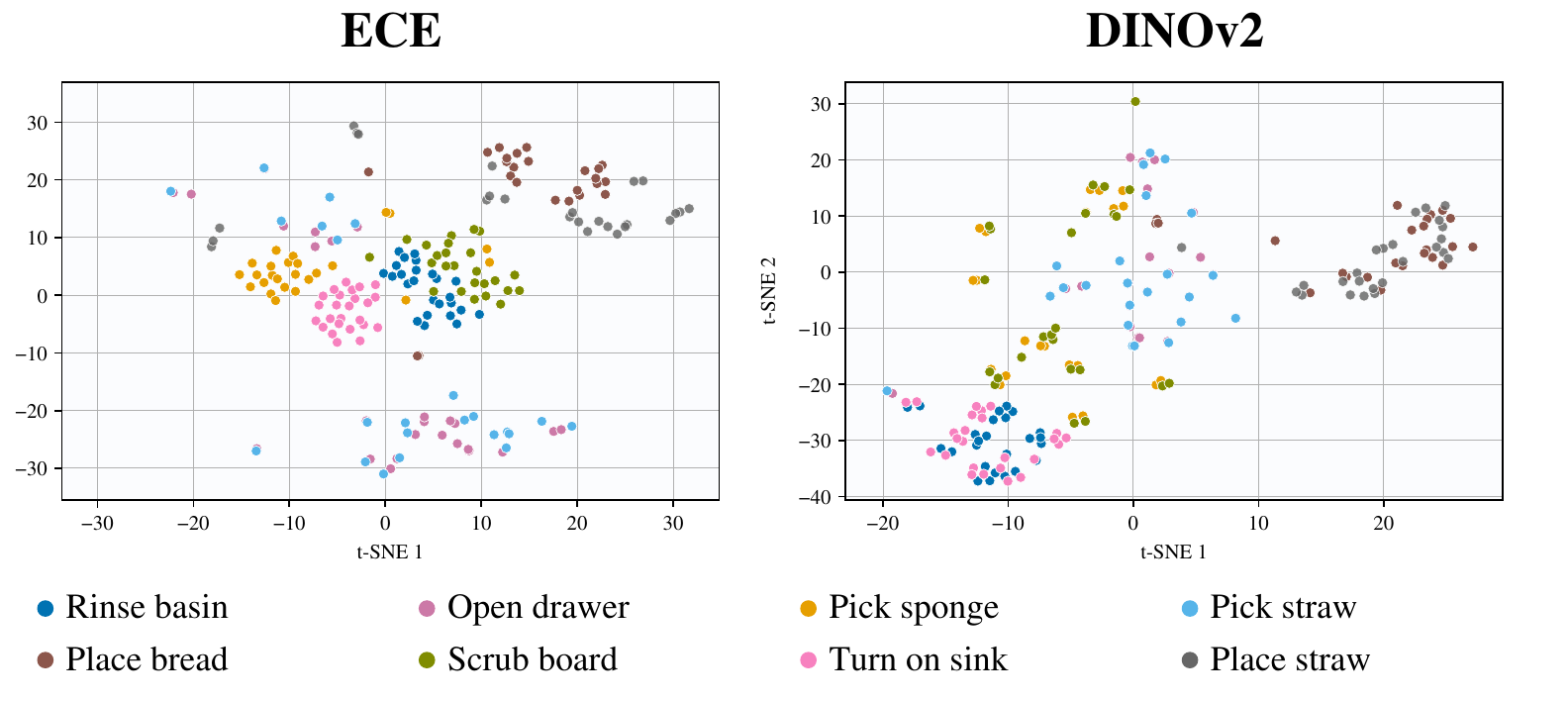}
\caption{\textbf{Event-embedding visualization.} ECE and DINOv2 embeddings are projected separately with cosine t-SNE at perplexity 30 and seed 42. Both panels display the same 197 events from eight classes, using coordinates fitted on all 317 test events. Each point represents an event; colors indicate event classes.}
\label{fig:semantic_tsne}
\end{figure}

Figure~\ref{fig:semantic_tsne} compares ECE and DINOv2 using t-SNE~\cite{vandermaaten2008tsne} on the same test events. ECE forms more distinct groups for several displayed event classes, complementing its stronger retrieval accuracy in Table~\ref{tab:semantic}.

\subsection{Ablation Study}
\label{sec:ablation}
ECE-only retains event encoding, memory, boundaries, and the state residual; ATM-only retains motion and command history and the action residual, with its event-code input fixed to zero. We train each variant separately with seed 42 and the same demonstrations and update budget. Each variant is evaluated on RoboCasa365 with 50 episodes per task across AS, CS, and CU (2,500 episodes), and 25 episodes per Composite-Seen task under each tempo intervention (400 episodes per condition). 

\begin{table}[!ht]
\centering\footnotesize
\caption{\textbf{Component ablations on RoboCasa365.} Success rates (\%) for task groups (top) and tempo interventions (bottom). $\dagger$ marks our backbone. Xiaomi-Robotics-1 and full-model values repeat Tables~\ref{tab:main} and~\ref{tab:time}.}
\label{tab:ablation}\label{tab:ablation_time}
\setlength{\tabcolsep}{5pt}
\begin{tabular*}{\columnwidth}{@{\extracolsep{\fill}}lccc@{}}
\toprule
Method & AS & CS & CU\\
\midrule
Xiaomi-Robotics-1$^{\dagger}$ &80.2&57.1&32.1\\
ECE-only &83.8&59.6&33.9\\
ATM-only &81.1&57.5&32.5\\
Full TempoLAM &\textbf{84.4}&\textbf{62.5}&\textbf{37.1}\\
\bottomrule
\end{tabular*}
\par\smallskip
\setlength{\tabcolsep}{3pt}
\begin{tabular*}{\columnwidth}{@{\extracolsep{\fill}}lcccc@{}}
\toprule
\multirow{2}{*}{Method} & \multicolumn{2}{c}{Observation} & \multicolumn{2}{c}{Execution speed}\\
 & $2\times$ & $0.5\times$ & $0.75\times$ & $1.25\times$\\
\midrule
Xiaomi-Robotics-1$^{\dagger}$ &41.5&47.3&44.0&48.5\\
ECE-only &42.3&49.5&45.0&51.8\\
ATM-only &47.8&50.8&49.3&54.5\\
Full TempoLAM &\textbf{51.3}&\textbf{53.8}&\textbf{53.5}&\textbf{57.0}\\
\bottomrule
\end{tabular*}
\end{table}
Table~\ref{tab:ablation} shows that full TempoLAM outperforms both single-component variants in every reported condition. Removing ATM reduces Composite-Seen and Composite-Unseen success by 2.9 and 3.2 points; removing ECE reduces them by 5.0 and 4.6 points. Under $2\times$ observation intervals, success falls from 51.3\% to 42.3\% without ATM and to 47.8\% without ECE. These reductions demonstrate that both event content and tempo conditioning contribute to task completion and robustness.

\subsection{Parameter and Inference Efficiency}
\label{sec:efficiency}
\begin{table}[!ht]
\centering\footnotesize
\caption{\textbf{Inference cost on RoboCasa365 with one RTX 5090.} Latency is measured per 16-step action chunk, including input preprocessing; memory is peak reserved GPU memory.}
\label{tab:efficiency}
\setlength{\tabcolsep}{3pt}
\begin{tabular*}{\columnwidth}{@{\extracolsep{\fill}}lccc@{}}
\toprule
Method & P50 (ms) & P95 (ms) & Peak reserved (GiB)\\
\midrule
Xiaomi-Robotics-1 & \textbf{169.52} & \textbf{174.51} & \textbf{9.754}\\
TempoLAM & 177.66 & 183.43 & 10.075\\
\bottomrule
\end{tabular*}
\end{table}
TempoLAM adds approximately 4.0M trainable parameters, with 3.56M retained at inference. As shown in Table~\ref{tab:efficiency}, median latency increases by 8.14\,ms (4.8\%) and peak reserved memory by 0.321\,GiB (3.3\%).

\section{Conclusion}
TempoLAM combines persistent event content with adaptive tempo conditioning. Causal ECE maintains an active event code and ordered past-event memory, while ATM summarizes timestamped visual changes and past commands. Additive residuals connect these complementary conditions to a pretrained action policy. Results on RoboCasa365 and RoboDojo demonstrate gains in task success, event-semantic accuracy, and resilience to execution-tempo changes, with further improvements over the baseline on physical manipulation tasks.

\label{mainbodyend}
\par\medskip
\section*{LLM Usage Statement}
OpenAI Codex and ChatGPT assisted with literature retrieval, method and experimental protocol development, and code development. The authors are responsible for verifying the scientific claims, references, implementation, experimental evidence, and final text.\par
{\small\bibliographystyle{ieeenat_fullname}\bibliography{references}}
\clearpage
\appendix
\makeatletter
\renewcommand\paragraph{\@startsection{paragraph}{4}{\z@}{.8ex plus .2ex minus .2ex}{-1em}{\normalfont\normalsize\bfseries}}
\makeatother
\section{Event Content Encoder}
\label{app:candidates}
This section supplements the event-content computation in Section~\ref{sec:ece}: visual preprocessing, causal encoding, and event-memory updates.

\paragraph{Visual features and event intervals.}
We use frozen DINOv2 ViT-B/14~\cite{oquab2024dinov2}. Concatenating its 768-dimensional CLS token and mean patch token gives the 1,536-dimensional feature $v_t$. The primary view is the right-side camera in RoboCasa365 and the head camera in RoboDojo; XR-1 retains its native multi-camera inputs. Proprioception is standardized using training-split statistics, and the native language encoder provides a pooled instruction embedding. The projections in Eq.~\ref{eq:state} map these inputs to the state and instruction token space.

UVD~\cite{zhang2024uvd} decomposes each demonstration backward from its final feature row. For an endpoint $b$, it computes Euclidean distances to $v_b$ over the remaining prefix and normalizes the curve by the distance from the prefix's first feature to $v_b$. The supplied preprocessing configuration uses RBF kernel regression on the discrete feature-row indices, with $\gamma=0.08$ and no fixed backward window. Starting from the latest strict local maximum, it selects an index $j$ satisfying $b-j>18$ and $j>18$, then repeats with endpoint $j$. Thus, the interval parameter is measured in feature rows rather than seconds. Discovery stops when no eligible maximum remains. The boundaries are ordered chronologically, with the episode start and final observation included, to provide the targets in Appendix~\ref{app:temporal_training}.

\paragraph{Encoder configuration.}
The Transformer in Section~\ref{sec:ece} uses pre-normalization, eight attention heads, and a 1,024-dimensional GELU feed-forward layer. Memory codes are projected from 128 to 256 dimensions. Token-type and within-group position embeddings distinguish instruction, memory, and state tokens. The instruction and memory form a prefix visible to every state token; only available tokens are supplied, and attention to future state tokens is masked. The latest state output supplies $c_t$ in Eqs.~\ref{eq:ece} and~\ref{eq:boundary}.

\paragraph{Event memory.}
The memory update follows Section~\ref{sec:ece}: repeated event occurrences occupy separate ordered entries, the observation window persists across switches, and the active entry token is replaced. Threshold calibration evaluates validation boundary F1 on $\{0.05,0.06,\ldots,0.95\}$ using the decision $q_t>\tau$. It selects the F1-maximizing threshold, taking the smaller threshold in a tie. Calibration uses validation queries replayed with UVD boundary updates.

\section{Adaptive Temporal Mapping and Policy Conditioning}
\label{app:action_interface}
This section supplements Sections~\ref{sec:tqm} and~\ref{sec:control}, specifying the history used by ATM and the placement of its policy condition.

\paragraph{History construction.}
ATM uses the timestamp-dependent update in Eqs.~\ref{eq:motion}--\ref{eq:tempo}, with a 64-dimensional motion projection, a 128-dimensional signed/absolute EMA state, and time constant $\kappa=0.5$ seconds. Updates use actual timestamps, accounting for gaps between available observations; a new event resets the filter to zero and uses its current feature as the reference.

Let $s_{a_e}$ denote the entry timestamp. The command summary covers $[\max(s_t-0.5,s_{a_e}),s_t)$ and averages normalized issued commands and their absolute values, weighted by execution duration within this window. Normalization uses XR-1's stored per-coordinate action statistics. Thus, ATM pairs recent visual motion with the executed command history for the same event. The MLP in Eq.~\ref{eq:tempo} has hidden width 128, GELU activation, and a 64-dimensional output.

\paragraph{Residual interface.}
We use the projection architecture and injection locations defined in Section~\ref{sec:control} and Eq.~\ref{eq:bridge}, including zero-initialized final layers and reuse of each condition throughout a chunk's flow decoding. The same interface is used for both simulation benchmarks and Piper adaptation.

\section{Training Data and Optimization}
\label{app:temporal_training}
This section expands the joint objective in Section~\ref{sec:training} and gives the data splits used in the experiments.

\subsection{Demonstrations and Data Splits}
RoboCasa365 uses the complete Human300 collection~\cite{nasiriany2026robocasa365}: 30,000 demonstrations from 300 tasks, including 65 atomic and 235 composite tasks. RoboDojo~\cite{chen2026robodojo} uses 100 demonstrations for each of 28 training tasks in Generalize, Precision, and Long-Horizon, totaling 2,800; Open is used for evaluation. Complete trajectories are split into 70\% training and 30\% validation, giving 21,000/9,000 trajectories for RoboCasa365 and 1,960/840 for RoboDojo. The 60 three-camera Piper demonstrations are split into 16 training and four validation trajectories per task (48/12 overall). Validation trajectories are used for model selection.

\subsection{Action and Event Objectives}
\paragraph{Action prediction.}
Let $A_t^*$ be a normalized demonstrated action chunk, $\xi$ standard Gaussian noise, and $\lambda\in[0,1]$ the flow interpolation time. The noisy input is $A_t^\lambda=(1-\lambda)\xi+\lambda A_t^*$. Write $V_\theta$ for the policy's flow field, $C_\psi(\mathcal H_t,\ell)$ for its adapted conditions, and $\|\cdot\|_{\rm valid}^2$ for mean squared error over valid action entries. The native flow-matching objective~\cite{lipman2023flowmatching} is
\begin{equation}
 \mathcal L_{\rm act}=\tfrac12\mathbb E\left[
 \left\|V_\theta(A_t^\lambda,\lambda;C_\psi)
                 -(A_t^*-\xi)\right\|_{\rm valid}^{2}\right].
\label{eq:app_flow}
\end{equation}
Flow-time sampling and action normalization follow XR-1. The flow field also receives its native visual--language context. Noisy target actions enter only the action decoder; ECE and ATM use the observation and command prefix. In simulation, gradients pass through the frozen decoder to train the added conditions.

\paragraph{Boundary and effect targets.}
For ordered UVD boundaries $B_0<\cdots<B_J$, an event entry $a_e\in[B_j,B_{j+1})$ is assigned endpoint $b_e=B_{j+1}$. At a replan time $t$, its boundary target is $y_t=\mathbf1[t\ge b_e]$. The endpoint decoder $f_{\rm eff}$ is a two-layer MLP with hidden width 256, predicting a 1,536-dimensional visual displacement from the committed code. Let $\sigma_v$ contain training-split displacement scales and $\rho_1$ denote elementwise Huber loss with unit transition. The auxiliary losses are
\begin{align}
 \mathcal L_b&=\mathbb E\big[-y_t\log q_t-(1-y_t)\log(1-q_t)\big],
 \label{eq:app_boundary}\\
 \mathcal L_{\rm eff}&=\mathbb E\left[
 \operatorname{mean}\rho_1\!\left(
 \frac{f_{\rm eff}(z_e)-(v_{b_e}-v_{a_e})}{\sigma_v}\right)\right].
\label{eq:app_effect}
\end{align}
The effect objective supervises the same entry code used by the policy, with future features serving as targets. Boundary training balances positive and near-boundary negative queries. Intervals lacking an observed endpoint contribute action learning but are excluded from endpoint regression and positive boundary supervision. The weights in Eq.~\ref{eq:train} remain fixed at $\lambda_b=\lambda_{\mathrm{eff}}=0.1$.

\subsection{Sequential Replay and Adaptation}
Observation and command prefixes are replayed in order. In the first epoch, UVD boundaries organize memory updates; thereafter, half the replay sequences use predicted boundary decisions and half use UVD boundaries. All stored event codes come from the current causal encoder. Gradients pass through committed codes over unrolls of up to 16 chunks, shortened at trajectory or optimizer-batch boundaries; earlier context is recomputed and detached. Discrete switching decisions are held fixed during each gradient update.

Joint optimization uses AdamW, an effective batch of 64 action windows (except the final partial batch of an epoch), learning rate $2\times10^{-5}$, weight decay $0.01$, and gradient clipping at norm 1. The trainable parameters include ECE, ATM, their input and condition projections, and the endpoint decoder. DINOv2 and XR-1 remain frozen in simulation. Checkpoints are selected by validation action loss, and the endpoint decoder is removed at inference. The supplied simulation configurations specify 10 epochs and seed 42. The matched-encoder recipes use a common epoch budget, data split, and effective batch size. Validation is evaluated after each epoch, and the checkpoint with the lowest validation action loss is retained.

For Piper, both methods fully fine-tune XR-1 on the collected demonstrations. TempoLAM additionally trains its new modules through the same residual interface, updating both $\theta$ and $\psi$ while keeping DINOv2 frozen. This is the real-robot adaptation described in Section~\ref{sec:realworld}.

\section{Experimental Protocols}
\label{app:eval_details}
The following details follow the order of the experiments in Section~\ref{sec:experiments}; task definitions and results remain in the main paper.

\subsection{Benchmark Execution}
XR-1 uses three camera inputs, four history frames, and five Euler steps. RoboCasa365 runs at 20\,Hz with 16-step chunks, and RoboDojo at 25\,Hz with 30-step chunks. In the reference implementation, RoboCasa's nominal observation interval is $0.1$ seconds. Training and deployment select visual histories on the observation clock, while command histories and action targets retain the native control timestamps. Generalize divides each task's 50 evaluation episodes into 25 standard-scene and 25 randomized-scene episodes.

\subsection{Execution-Tempo Interventions}
The schedule in Section~\ref{sec:timeexp} starts at nominal tempo and alternates between nominal and perturbed settings. By default, the supplied schedule generator samples each segment length independently and uniformly from the integers $\{4,5,6,7,8\}$, in action chunks. Switch indices are generated before rollout, independently of event boundaries and model predictions. The same saved schedule is used for both policies at a given initial state. Observation-interval changes alter the available history: XR-1 uses four frames and ECE up to eight states on the modified observation clock, with ATM using their actual timestamps.

For execution-speed multiplier $s$, a planned chunk has target duration $0.8/s$ seconds. Its command sequence is sampled on the 20\,Hz control grid, giving a duration quantized in $0.05$-second increments. The implementation uses $N=\max(1,\lfloor16/s+0.5\rfloor)$ commands: $s=0.75$ and $1.25$ yield 21 and 13 commands, respectively. An incremental-action interface first reconstructs cumulative targets, resamples this reference, and converts consecutive targets back to increments, retaining its endpoint. The planned path supplies the reference in command coordinates. Finite-rate execution is subject to sampling and controller discretization. Gripper and discrete commands are represented as piecewise-constant signals on the control grid. Sampling can shift transition times or omit intermediate waypoints and short-lived states under compression. The number of executed commands can differ from the 16 predicted actions. ATM receives the resulting command history and observed motion, while the tested multiplier is withheld from both policies.

\subsection{Event Retrieval and Visualization}
The DEV gallery and TEST queries cover 13 event classes on disjoint trajectories. Independently annotated entry times define the common query schedule. Each event record contains its trajectory ID, task, entry index, semantic label, and target label; entry indices must be distinct and within the trajectory. These records are shared across encoders. At each entry, an encoder reads the instruction, up to eight recent state tokens, and its own up to eight prior-event codes. The resulting code is appended once to that encoder's memory. Semantic and target labels are used only for evaluation, not as encoder inputs.

Temporal pooling concatenates the mean state features, projected instruction, and zero-padded ordered memory slots, followed by an MLP of hidden width 560. The causal GRU~\cite{cho2014learning} has hidden width 576 and a 256-dimensional output projection. Both produce normalized 128-dimensional codes and share ECE's action interface, UVD supervision, losses, optimizer, and epoch budget. Their parameter counts differ from ECE by less than 5\%. Validation action loss selects checkpoints. The DINOv2 reference averages the same visual-history features at each query.

A retrieval hit requires exact equality of both the semantic label and the target label; within-task retrieval restricts the gallery to the query task. Endpoint features are also excluded from query inputs. Query and gallery trajectory IDs are checked for overlap before scoring. Scores are averaged within each test trajectory and then across trajectories equally. For Figure~\ref{fig:semantic_tsne}, cosine t-SNE is fitted separately to ECE and DINOv2 embeddings of all 317 TEST events, with perplexity 30, seed 42, and 1,000 iterations. Both panels display the same eight classes (197 events) from these coordinates; class labels determine colors.

\subsection{Component Ablations}
Component definitions follow Section~\ref{sec:ablation}. ECE-only retains boundary and effect supervision. ATM-only trains with the action objective, uses a zero event-code input, resets its motion filter only at episode start, and summarizes commands over the trailing 0.5 seconds without an event-boundary restriction. All variants share demonstrations, optimizer settings, the configured training budget, retained-module widths, and validation-based checkpoint selection. Evaluation uses the task-group and tempo-intervention protocols in Section~\ref{sec:ablation}.

\end{document}